\documentclass[conference]{IEEEtran}
\IEEEoverridecommandlockouts
\usepackage{cite}
\usepackage{amsmath,amssymb,amsfonts}
\usepackage{algorithmic}
\usepackage{graphicx}
\usepackage{textcomp}
\usepackage{xcolor}

\usepackage{orcidlink}
\usepackage{tikz}
\usetikzlibrary{arrows.meta,calc,decorations.markings,decorations.pathreplacing,shapes.geometric}
\usepackage{standalone}
\def\BibTeX{{\rm B\kern-.05em{\sc i\kern-.025em b}\kern-.08em
    T\kern-.1667em\lower.7ex\hbox{E}\kern-.125emX}}
\usepackage{eso-pic}
\AddToShipoutPictureBG*{\AtPageLowerLeft{\put(\LenToUnit{0.5\paperwidth},\LenToUnit{0.42in}){\makebox[0pt][c]{\parbox[b]{\textwidth}{\centering\scriptsize Accepted to IEEE AIxVR 2027. \copyright~2027 IEEE. Personal use of this material is permitted. Permission from IEEE must be obtained for all other uses, in any current or future media, including reprinting/republishing this material for advertising or promotional purposes, creating new collective works, for resale or redistribution to servers or lists, or reuse of any copyrighted component of this work in other works.}}}}}
\begin{document}

\title{Every Pose That Fits:\\ Registering Close-Range Partial Views
\thanks{This research was funded by the Service Public de Wallonie (SPW Recherche) under the WAL4XR project (Grant No. 2310144). C. De Vleeschouwer is funded by the Fonds de la Recherche Scientifique - FNRS. Computational resources have been provided by the Consortium des \'{E}quipements de Calcul Intensif (C\'{E}CI), funded by the Fonds de la Recherche Scientifique de Belgique (F.R.S.-FNRS) under Grant No. 2.5020.11 and by the Walloon Region.}
}
\author{\IEEEauthorblockN{Elias De Smijter\textsuperscript{1,2,3}\,\orcidlink{0009-0009-1059-4360},
Renaud Detry\textsuperscript{2,3,4}\,\orcidlink{0000-0003-0597-1167},
Christophe De Vleeschouwer\textsuperscript{1}\,\orcidlink{0000-0001-5049-2929}}
\IEEEauthorblockA{\textsuperscript{1}\textit{UCLouvain, ICTEAM, Dept. Electrical Engineering} \\
\textsuperscript{2}\textit{KU Leuven, Dept. Electrical Engineering, Research unit Processing Speech and Images} \\
\textsuperscript{3}\textit{Flanders Make@KU Leuven} \\
\textsuperscript{4}\textit{KU Leuven, Dept. Mechanical Engineering, Research unit Robotics, Automation and Mechatronics} \\
\{elias.desmijter, christophe.devleeschouwer\}@uclouvain.be, renaud.detry@kuleuven.be}
}

\maketitle

\begin{abstract}
We present an estimator that predicts the set of all poses at which a close-range partial view of an object fits its CAD model, rather than a single pose. Such sets arise when extended reality (XR) headsets anchor virtual content by registering the model to their depth sensor's partial point cloud. Up close, beyond symmetries, which make only the orientation ambiguous, repeated structure can make the location ambiguous too. A flow matching model, trained with labels redrawn from the exact fits of each view, generates pose samples spread over this set, and a short point-to-plane fit makes each one precise. We also introduce a synthetic benchmark of sheet-like objects in which this set is known for every view. On held-out objects, 94\,\% of our samples are valid registrations, against at most 65\,\% for learned baselines and 48\,\% for multi-start ICP, whose wider coverage comes from fits that sensor noise alone admits.

\end{abstract}


\section{Introduction}
\label{sec:introduction}
In industrial settings, extended reality (XR) applications such as assembly, maintenance or inspection overlay virtual annotations on physical objects, which requires the object's pose relative to the headset \cite{pose_est_ar_survey}. Given the object's CAD model and a partial point cloud from the headset's depth sensor \cite{metaquestdepth,hololens2_research_mode}, this pose follows from registration, the rigid transformation that aligns the two.

This presumes that the alignment is unique. However, at close range, the sensor sees only the part of a large object in its field of view, and that part can fit the model in several places. A single pose then risks placing the annotation confidently in the wrong spot. Returning the set of possible poses makes the ambiguity explicit, so later stages can resolve it through tracking, more views or user input, or at least signal it.

\begin{figure}[t]
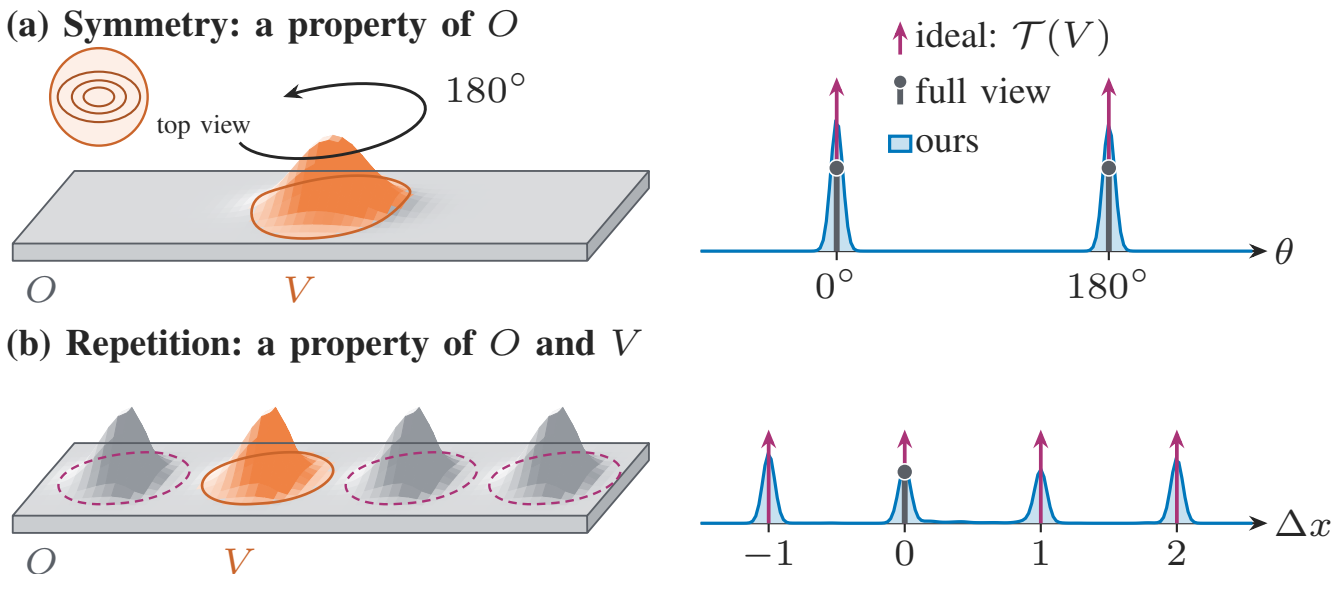

    \centering
    \includestandalone{figures/teaser}
    \caption{Two origins of ambiguity in a partial view $V$ (orange) of an object $O$ (grey). (a)~Symmetry: a $180^\circ$ rotation maps $O$ onto itself, so every view fits twice, even a full one. (b)~Repetition: $O$ has no symmetry, yet $V$, showing one tooth, fits on all four (dashed), while a full view fits once. Right: ideal deltas for the partial-view transporter $\mathcal{T}(V)$ (purple) and for a full view (grey), and the density of our samples.}
    \label{fig:teaser}
\end{figure}

To describe this set, let $V$ be the observed point cloud in the sensor frame. The \textit{partial-view transporter} $\mathcal{T}(V)$ is the set of rigid motions $g$ under which the sensor, carried along by $g$, would have recorded the same observation of the object $O$, up to its noise level. Each member carries $V$ onto $O$ and is an equally valid registration, its inverse an equally valid pose. They relate in two ways, separated in Fig.~\ref{fig:teaser}.

A \textit{symmetry} (Fig.~\ref{fig:teaser}a) depends on the object alone: a rigid motion that maps $O$ onto itself and composed with any member of $\mathcal{T}(V)$ gives another. Symmetries leave the object in place, make only its orientation ambiguous, and are how pose estimation usually describes ambiguity \cite{bop_benchmark,symmetry_object_pose,implicit_pdf}. A \textit{repetition} (Fig.~\ref{fig:teaser}b) is any other relation and also depends on the observation: the observed part fits elsewhere on $O$ without $O$ mapping onto itself, until the view includes a part that tells the places apart. At close range, the field of view often cuts that part off, so the repetition displaces the object, as along a rack with identical slots, and makes its location ambiguous, a case pose estimation has so far left out.

\begin{figure*}[t]
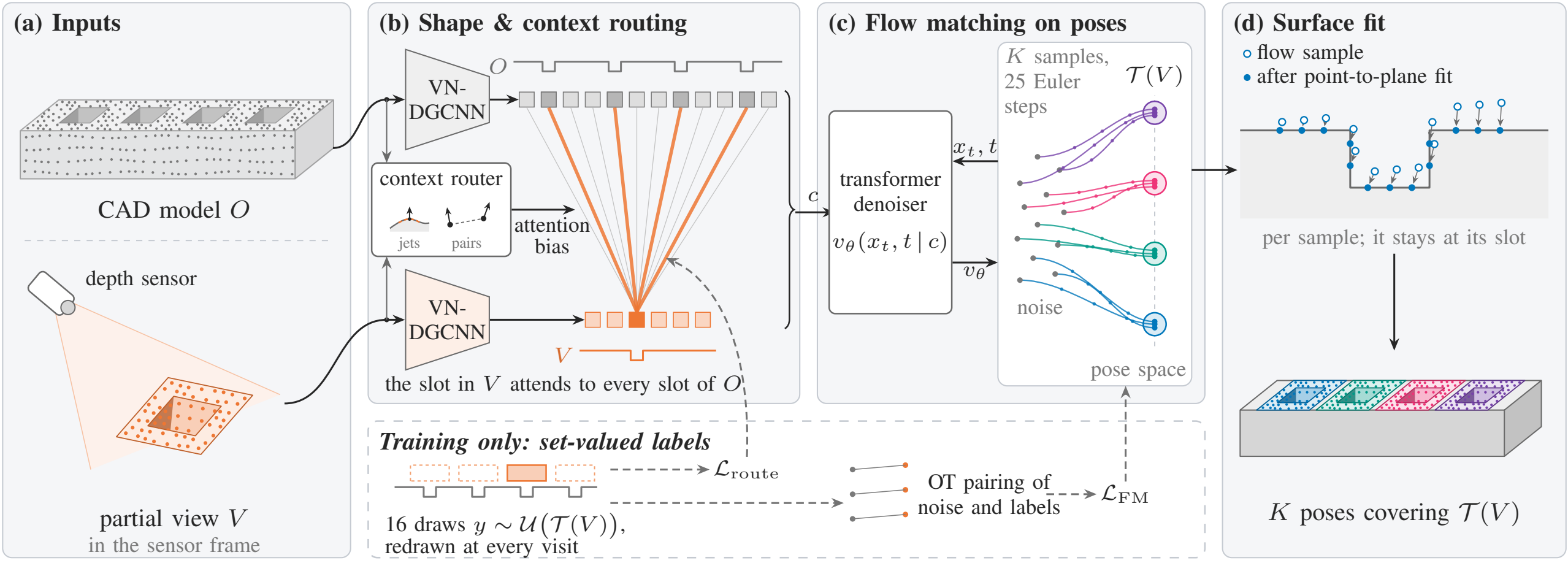

    \centering
    \scalebox{0.95}{\includestandalone{figures/method_overview}}
    \caption{Overview on a rack with four identical slots. (a)~The CAD model $O$ as a point cloud and a partial view $V$ of one slot. (b)~A VN-DGCNN encodes each cloud into anchor features; a router (Sec.~\ref{sec:routing}), matching by local shape and arrangement, tells each anchor of $V$ where on $O$ to gather features. (c)~Flow matching, trained on labels redrawn from $\mathcal{T}(V)$, carries $K$ noise samples onto it. (d)~A point-to-plane fit refines each sample within its slot.}
    \label{fig:method_overview}
\end{figure*}

Since $\mathcal{T}(V)$ is a set, we approximate it with a generative model. Every sample that is part of $\mathcal{T}(V)$ is a valid registration, whereas regression tends to average valid registrations into one that is none of them. We use a flow matching model \cite{flow_matching}, conditioned on the partial view and the CAD point cloud and trained with labels drawn from $\mathcal{T}(V)$, so that its samples jointly cover the set. As a learned flow is imprecise close to the data, each sample is then refined on its own by a few point-to-plane iterative closest point (ICP) \cite{icp} iterations. Starting near a member of $\mathcal{T}(V)$, this short fit nearly always converges, whereas multi-start ICP reaches only the members whose basins its blind starts happen to hit. Discarding its poor fits makes it precise but cannot add the members it missed.

In summary, our contributions are threefold:
\begin{itemize}
    \item We formulate registration from a partial view as set-valued, with $\mathcal{T}(V)$ as its target.
    \item We approximate $\mathcal{T}(V)$ with a flow matching model whose samples are each refined by a short surface fit.
    \item We introduce a benchmark of synthetic objects with $\mathcal{T}(V)$ known for every observation.
\end{itemize}
On held-out objects of the training shape families, nearly all our samples are valid registrations, against at most half for multi-start ICP, which covers more of $\mathcal{T}(V)$ only where sensor noise widens it. On new shape families, the approach still fails.

\section{Related Work}
\label{sec:relatedwork}
Most registration methods return one rigid transformation per observation, whether they refine locally, like ICP \cite{icp,icp2}, or search globally, through FPFH with RANSAC \cite{fpfh} or learned correspondences \cite{predator,geotransformer}. Some zero-shot pose estimators share our inputs, a CAD model and an observation, and likewise return one pose \cite{megapose,foundationpose}. Returning one leaves out the repetitions \cite{partial_symmetries,slippable_motions}, and the few registration methods that return several do not aim at $\mathcal{T}(V)$: they find other copies of the object \cite{miretr}, the spread within one basin \cite{bayesian_icp}, or one registration per basin that random starts happen to reach \cite{icp}, which makes multi-start ICP our baseline.

Returning several poses is more established in pose estimation, which describes ambiguity with distributions, first over rotations only \cite{implicit_pdf,cox2026handover}, then over SE(3) with a hierarchical grid \cite{spyropose} and with diffusion models from RGB images \cite{rgb_pose_diffusion} and point clouds \cite{depth_pose_diffusion}. These distributions cover ambiguities that keep the object in place, not repetitions that displace it. Flow matching \cite{flow_matching} and diffusion models \cite{diffusion} have also been used for registration \cite{diffusionreg,rpf,rap} and 6D pose \cite{flose,funflow6d}, but there they produce a single estimate. Our flow instead samples poses directly and outputs every sample.

Benchmarks in both fields annotate one ground truth per observation, up to object symmetries \cite{bop_benchmark}, so on low-overlap benchmarks such as 3DLoMatch \cite{predator} a registration onto a repetition counts as a failure. BOP-Distrib \cite{bop_distrib} grades estimates against per-image sets of valid poses, but builds them from the object's symmetries at a single location, so a \textit{repetition} is not in the set. EgoXtreme \cite{egoxtreme} records objects at close range, but scores one estimate per image. Our benchmark pairs close-range views with all of $\mathcal{T}(V)$.

\section{Method}
Our method has two stages (Fig.~\ref{fig:method_overview}): a flow matching model samples $K$ poses on $\mathcal{T}(V)$, and a point-to-plane fit refines each.

\subsection{Problem Setup}
Both input clouds are centred, $O$ in the object frame and $V$ in the sensor frame, at an arbitrary orientation. The network predicts poses $(R,\mathbf{t})$, with $p_V = R\,p_O + \mathbf{t}$, which carry $O$ into the frame of the sensor and are correct, or lie in $\mathcal{T}(V)$, when their inverse carries $V$ onto $O$. We represent a pose by its translation and the 6D representation of its rotation, the first two columns of $R$, which Gram--Schmidt orthogonalisation maps back to a rotation \cite{6drotation}, so that flow matching runs in the Euclidean space $\mathbb{R}^9$. Translations are divided by their standard deviation over the training set: unscaled, they would carry little weight in the squared loss of flow matching and be fixed only at the very end of the path from noise to pose \cite{balanced_loss}.

\subsection{Shape and Context Routing}
\label{sec:routing}
To cover $\mathcal{T}(V)$, the flow's condition must say how $V$ is turned relative to $O$ and every place on $O$ where it fits. As $V$ arrives at an arbitrary orientation, an encoder invariant to rotations would discard the very rotation the flow must output, while a non-equivariant one would have to learn every orientation from data. Each cloud is therefore encoded by its own VN-DGCNN, a DGCNN \cite{dgcnn} made rotation-equivariant with vector neurons \cite{vectorneurons}, whose features turn with the cloud. Its features at a few \textit{anchors}, points chosen by farthest-point sampling, are the cloud's \textit{anchor features}.

Locating the parts of $V$ on $O$ requires matching them, for which the anchor features are poor keys: not being translation-invariant, they differ for the same surface in $V$ and $O$. We therefore compute the match separately, as a \textit{routing map} that scores every anchor of $O$ for each anchor of $V$. It routes each anchor of $V$ to the anchors of $O$ it matches, from which the attention described below gathers features. Its network, the \textit{router}, sees only frame-independent inputs, first the local shape around each anchor: curvatures and other invariants of local jets \cite{jets}. As a repetition looks alike in several places, attention layers \cite{attention} add context: within each cloud, the arrangement of the surrounding anchors \cite{geotransformer}, and across the clouds, the codes of $V$ and $O$ adapt to each other. The cosine similarity of the final codes gives the routing map. A cross-entropy $\mathcal{L}_\mathrm{route}$ trains it towards where the labels place each anchor on $O$, and its gradient reaches only the router.

To give each anchor of $V$ its places on $O$, two cross-attention layers \cite{attention}, our \textit{shape- and context-keyed attention}, update each anchor feature $z^V_i$ of $V$ as $z^V_i \leftarrow z^V_i + W_o \sum_j a_{ij}\,(W_v z^O_j + W_p\,\phi(p_j))$, with $z^O_j$ the anchor features of $O$, $p_j$ the positions of their anchors and $\phi$ a Fourier encoding \cite{fourier_features}. Fourier-coded, several places reach an anchor of $V$ as a mixture rather than an average. The weights $a_{ij}$ are scored from the router's codes rather than the anchor features, plus the routing map, so that they follow shape and context, not position. The anchor features of $V$ themselves keep its orientation, which the router discards. The updated anchor features of $V$ and those of $O$ form the flow's condition $c$.

\subsection{Flow Matching on Poses}
\label{sec:fm}
The flow matching model \cite{flow_matching} learns a velocity field $v_\theta(x_t, t \,|\, c)$ that carries Gaussian noise $x_0$ to normalised poses $x_1 \in \mathbb{R}^9$. It is trained to regress the velocity $x_1 - x_0$ at $x_t = (1-t)\,x_0 + t\,x_1$ with a squared loss $\mathcal{L}_{\mathrm{FM}}$. The network is a transformer on a single token, an embedding of $x_t$, which cross-attends to $c$ and is modulated by $t$ \cite{adaln}.

As an observation has not one correct pose but the set $\mathcal{T}(V)$, the label is redrawn at every visit from the exact fits of $V$, the only members known in closed form (Sec.~\ref{sec:benchmark}), so the flow learns the uniform distribution on them. As the same point $x_t$ now lies on paths towards different members, the regression target during training is noisier. Each visit therefore pairs $n$ labels with $n$ noise samples by optimal transport and keeps one pair at random, so that noise flows towards a nearby member with both marginals exact \cite{otflow}. The same draws give the router its target (Sec.~\ref{sec:routing}), and the total loss is $\mathcal{L} = \mathcal{L}_{\mathrm{FM}} + \lambda\,\mathcal{L}_{\mathrm{route}}$.

At inference, $K$ noise samples are integrated in 25 Euler steps, with the rotation schedule of FrameFlow \cite{frameflow}, letting rotations settle before translations. No ranking, clustering or selection follows, as every sample is meant to lie in $\mathcal{T}(V)$.

\subsection{Surface Fit}
In our experiments, the flow places its samples near the right members of $\mathcal{T}(V)$ but leaves them a few millimetres off the surface. We therefore refine each sample with a few point-to-plane ICP \cite{polish} iterations between a subset of the points of $V$ and a dense point sample of the CAD model. The fit is local and, having no gradient along the directions in which $V$ slides over $O$, does not collapse a continuous set onto a few poses.

\section{Experiments}
\label{sec:experiments}

\subsection{Benchmark and Protocol}
\label{sec:benchmark}
\begin{figure}[t]
    \centering
    \includegraphics[width=\columnwidth]{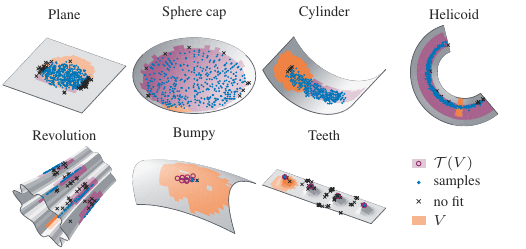}
    \caption{Where our refined samples (blue; crosses: no fit) place the centre of $V$ (orange) on one held-out object per family, against $\mathcal{T}(V)$ (purple). The samples spread over $\mathcal{T}(V)$, not only where $V$ was cut.}
    \label{fig:samples}
\end{figure}

As no benchmark gives $\mathcal{T}(V)$ per view, we use 4600 synthetic sheets, bounded surfaces without thickness, from seven families (Fig.~\ref{fig:samples}). Each view $V$ covers a median 7\,\% of its object with 1024 points, noisy by a median 0.2\,\% of its extent, so most members of $\mathcal{T}(V)$ are repetitions that displace the object. A bumpy control sheet fits $V$ in one place only.

The exact fits of $V$ follow from how each family is built: they move $V$ along a symmetry of the surface or, on teeth, from one bump to an identical one. The noise widens $\mathcal{T}(V)$ beyond these fits: poses near an exact fit match the noisy points of $V$ just as well. We therefore grade against every pose that places the points of $V$ within a tolerance $\tau$ of the exact surface, set per view just high enough that every exact fit passes. These poses form the reference set, collected offline with the exact surface and the true pose, both unavailable at inference: from the exact fits and densely seeded ICP runs, a walk over a fine pose grid adds every passing neighbour until none is left.

Precision is the share of samples that pass the $\tau$ test. Recall is the share of the reference set covered by the passing samples: a sample covers a member when it places the points of $V$ within 10\,\% of the object's diameter of where the member places them. The radius is coarse on purpose, so that on a continuous set recall reflects the spread of the samples rather than their number $K$, yet fine enough to keep neighbouring bumps on teeth apart on every held-out object. We report recall separately within this radius of an exact fit ($R_\mathrm{geom}$) and on the rest of $\mathcal{T}(V)$, which the noise adds ($R_\mathrm{noise}$).

We hold out a random 20\,\% of the objects and grade 40 of their views per family. The network sees 512 points of each cloud and is trained for 250k steps at batch 32, with $n=16$ and $\lambda=0.1$. At test time, we draw $K=512$ samples and refine each with 8 iterations on 256 points of $V$.

\subsection{Results on Held-Out Objects} 
\label{sec:results}
We compare with multi-start ICP from blind starts that set $V$ normal to normal on farthest-point samples of $O$, at several twists: 512 starts, or the best 512 of 1920. Two learned baselines are fine-tuned on our data: Rectified Point Flow (RPF) with our labels drawn from $\mathcal{T}(V)$, and GeoTransformer, keeping all its hypotheses, with one pose per view. The reference search repeats the reference set's collection without the true pose, but still fits the exact surface. All samples get our refinement, and refined uniform poses give a chance floor.

\begin{table}[t]
    \caption{Held-out objects, means over the seven families. $^\dagger$Uses the exact surface. $^\ddagger$On a slightly faster GPU than the others.}
    \label{tab:baselines}
    \centering
    \footnotesize
    \setlength{\tabcolsep}{3.5pt}
    \begin{tabular}{lccccc}
        \hline
        Method & $R_\mathrm{geom}$ & $R_\mathrm{noise}$ & $P$ & misfit (mm) & time (s) \\
        \hline
        ICP, 512 starts \cite{icp} & .92 & \underline{.90} & .27 & 7.2 & \underline{0.41} \\
        ICP, best 512 of 1920 \cite{icp} & .94 & \textbf{.92} & .48 & \textbf{2.2} & 1.55 \\
        GeoTransformer \cite{geotransformer} & .43 & .29 & .34 & 26.1 & \textbf{0.17} \\
        RPF \cite{rpf} & \underline{.99} & .77 & \underline{.65} & \underline{2.8} & 45$^\ddagger$ \\
        Ours & \textbf{.99} & .68 & \textbf{.94} & 3.8 & 0.72 \\
        \hline
        Reference search$^\dagger$ & .81 & .73 & .87 & 1.9 & 20 \\
        Uniform poses (floor) & .66 & .60 & .10 & -- & -- \\
        \hline
    \end{tabular}
\end{table}

Our samples cover $\mathcal{T}(V)$ near the exact fits at least as fully as any method and fit the surface most often (Table~\ref{tab:baselines}), as each starts its refinement near a member.  Multi-start ICP and RPF cover more of what the noise adds but fit less often, while our flow, whose labels are all exact fits, concentrates its samples near them. The reference search, our stand-in for an exhaustive search, takes nearly 30 times as long. In exchange, our model is learned: it holds on held-out objects of its training families, but not on new ones (Sec.~\ref{sec:locating}).

Each baseline fails in its own way. Although recall ignores its poor fits, multi-start ICP still misses members with narrow basins from its blind starts, most on revolution (.81 vs .97). RPF hedges between a view and its upside-down copy: on curved objects a third to half of its samples face the wrong way, which refinement cannot repair. GeoTransformer, trained with one pose per view, covers less than the floor.

Table~\ref{tab:ablation} isolates the parts of the model. With a single label per view, the flow covers only a third of the members near the exact fits, and without refinement almost no sample passes the $\tau$ test. The other components act mainly before refinement, keeping the flow's samples closer to the surface (misfit column). After refinement, they change $R_\mathrm{geom}$ by at most .01, about the difference between two training seeds (.005). Shape keys only, without context, costs the most of these, above all where $\mathcal{T}(V)$ is discrete (teeth, bumpy).

\begin{table}[t]
    \caption{Ablation on held-out objects: the full model, then each variant as a change from it. Columns as in Table~\ref{tab:baselines}, on separately drawn samples.}
    \label{tab:ablation}
    \centering
    \footnotesize
    \setlength{\tabcolsep}{4pt}
        \begin{tabular}{lcccc}
\hline
Variant & $R_\mathrm{geom}$ & $R_\mathrm{noise}$ & $P$ & misfit (mm) \\
\hline
Full model & .99 & .69 & .94 & 4.1 \\ \hline
w/o refinement & $-$.71 & $-$.50 & $-$.91 & -- \\
single label & $-$.68 & $-$.44 & $+$.02 & $-$.2 \\
w/o OT pairing & $-$.01 & $\pm$.00 & $-$.01 & $+$1.1 \\
w/o rotation schedule & $\pm$.00 & $+$.02 & $-$.02 & $+$.7 \\
w/o jets & $\pm$.00 & $+$.02 & $-$.01 & $+$.4 \\
w/o $\mathcal{L}_\mathrm{route}$ & $\pm$.00 & $+$.01 & $-$.01 & $+$.3 \\
shape keys only & $-$.01 & $+$.05 & $-$.05 & $+$1.6 \\
\hline
\end{tabular}
\end{table}

\subsection{Locating $V$ on $O$}
\label{sec:locating}
\begin{figure}[t]
    \centering
    \includegraphics[width=\columnwidth]{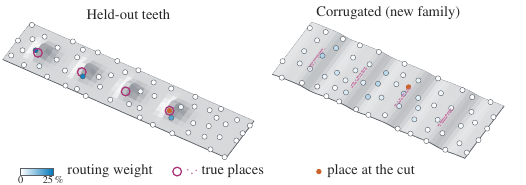}
    \caption{Routing weights (blue) of one anchor of $V$ over the anchors of $O$ (circles), with its true places (purple) and its place at the cut (orange). On held-out teeth, they concentrate at the true places; on a new family, corrugated sheets, they spread over the ribs, blind to $V$: the routing does not transfer.}
    \label{fig:routing}
\end{figure}

Before refinement, our samples are least precise where $\mathcal{T}(V)$ is narrow (teeth, bumpy): two to three times farther off the surface than where $V$ slides freely (plane, cylinder, sphere cap). Refinement repairs most of this but does least on revolution, whose views are smallest (Fig.~\ref{fig:samples}). The routing finds the right places (99\,\% of an anchor's weight on teeth, Fig.~\ref{fig:routing}), but only at anchor resolution; the flow does the rest.

On a new shape family, corrugated sheets, the routing no longer tells where $V$ lies. It does favour the ribs (Fig.~\ref{fig:routing}), but puts no more routing weight near the true places on $O$ of an anchor of $V$ than when given the view of another corrugated sheet: it responds to what all such sheets share, not to $V$. After refinement, the samples cover less of $\mathcal{T}(V)$ than the floor. Given the true routing instead, about three times as many samples land near the right places, yet still centimetres off: the routing is the first part to fail to transfer, but not the only one.

\section{Conclusion}
For XR annotation at close range, we recover $\mathcal{T}(V)$, the set of valid registrations of a partial view to a CAD model. On a benchmark with $\mathcal{T}(V)$ known for every view, our flow matching model, trained on set-valued labels, covers it near the exact fits and, once refined, fits the surface most often.

Four limitations remain. The routing that tells where $V$ lies on $O$ does not transfer to new shape families. It also sees $O$ through a fixed number of feature-blind anchors, so on a large object a small distinguishing feature may lie far from every anchor. The flow, trained on exact fits only, covers just two thirds of what the noise adds. Last, all results are on synthetic sheets; real depth sensors add structured noise, missing data and clutter that the benchmark does not model.

Besides addressing the mentioned limitations, future work should extend the input from point clouds to RGB(D) images, as captured by most XR headsets, and exploit time: as the user moves, successive views can narrow $\mathcal{T}(V)$ down to the registrations that fit them all.

\bibliographystyle{IEEEtran}
\bibliography{references}

\end{document}